\documentclass[letterpaper]{article} \usepackage{aaai2027}  
\usepackage{makecell}
\usepackage{bm}
\usepackage{amsmath,amssymb}
\usepackage{subfig}
\usepackage{multirow}

\usepackage{booktabs}
\usepackage[ruled,linesnumbered]{algorithm2e}
\usepackage{soul}
\usepackage[most]{tcolorbox}
\usepackage{pifont}
\usepackage[table]{xcolor}

\usepackage{wasysym}
\usepackage{fontawesome}

\usepackage{diagbox}

\definecolor{MyGreen}{HTML}{009944}
\definecolor{MyOrange}{HTML}{ff8000}
\definecolor{GMagenta}{HTML}{e4007f}
\definecolor{MyPurple}{HTML}{58429B}
\definecolor{MyRed}{HTML}{b8534f}
\definecolor{MyBlue}{HTML}{6b8ebe}

\definecolor{MyDeepRed}{HTML}{cc0000} \definecolor{MyDeepBlue}{HTML}{0066cc} 
\definecolor{MyNewGreen}{HTML}{62795f}
\definecolor{MyNewLightGreen}{HTML}{66c28f}
\definecolor{MyYellow}{HTML}{d6b656}

\usepackage[hyphens]{url}  \usepackage{graphicx}    \usepackage{natbib}  \usepackage{caption} 
\title{MoG: Exploring Efficient 3D Gaussian Splatting with Mixture of Gaussians via Dynamic Routing}
\author{
    Bainian Liu\textsuperscript{\rm 1}\equalcontrib,
    Haomin Li\textsuperscript{\rm 1}\equalcontrib,
    Fangxin Liu\textsuperscript{\rm 1,2}\corresponding,
    Bowen Zhu\textsuperscript{\rm 1},
    Zongwu Wang\textsuperscript{\rm 1,2},\\
    Chenyang Guan\textsuperscript{\rm 1},
    Li Jiang\textsuperscript{\rm 1,2},
    Haibing Guan\textsuperscript{\rm 1}
}
\affiliations{
    \textsuperscript{\rm 1}School of Computer Science, Shanghai Jiao Tong University, Shanghai, China\\
    \textsuperscript{\rm 2}Shanghai Qi Zhi Institute, Shanghai, China\\
    liubainian@sjtu.edu.cn, haominli@sjtu.edu.cn, liufangxin@sjtu.edu.cn
}

\begin{document}

\maketitle

\begin{abstract}
3D Gaussian Splatting (3DGS) enables real-time novel view synthesis with high visual quality, but its large number of Gaussians leads to substantial GPU memory consumption and rendering cost. Existing pruning methods typically produce a static set of Gaussians, despite the fact that a Gaussian's contribution can vary significantly across views. In this paper, we propose MoG, a view-adaptive routing framework that dynamically selects Gaussians during rendering. MoG augments each Gaussian with a lightweight 16-byte routing attribute and uses a straight-through estimator to update routing parameters even for suppressed Gaussians, allowing their selection to be revised during training. Experiments show that MoG reduces the average active Gaussians per view by 63\% while preserving or even slightly improving rendering quality. Coupled with a memory-efficient runtime design, MoG reduces peak GPU memory usage by 60\% compared to vanilla 3DGS, enabling high-quality real-time rendering on resource-constrained hardware.

\end{abstract}

\begin{links}
    \link{Code}{https://github.com/QianQNanami/MoG}
\end{links}

\section{Introduction}

\begin{figure}[t] 

    \centering
        \includegraphics[width=1\linewidth]{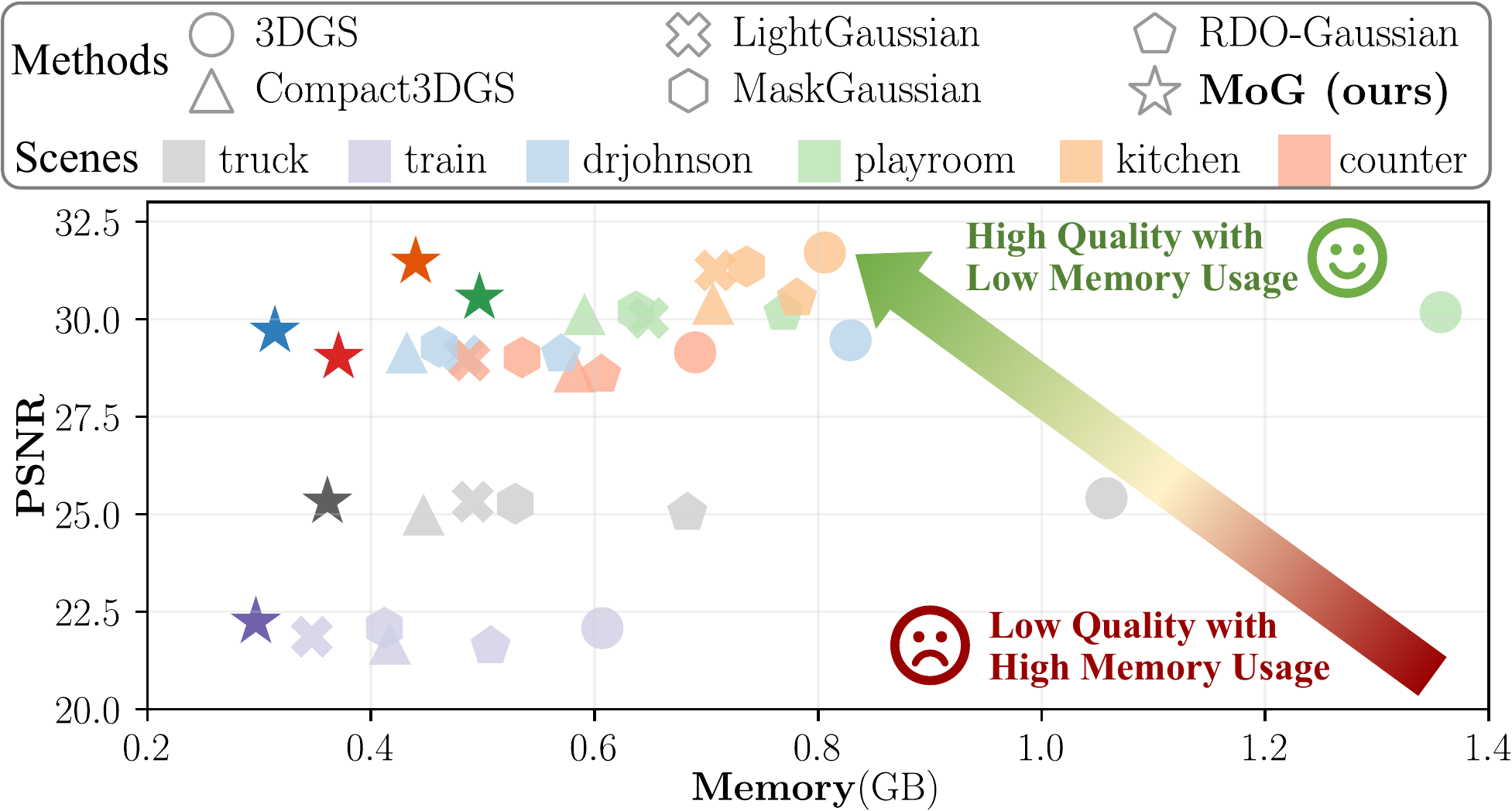}
                \caption{Rendering quality and peak GPU memory usage (RTX 3090) of MoG and existing 3DGS optimization methods on six scenes from three datasets. Colors denote scenes and marker shapes denote methods. Higher PSNR and lower memory usage are preferred.}
    \label{fig: profiling}
    \end{figure}

Novel view synthesis and real-time rendering are fundamental tasks in computer vision and graphics. While Neural Radiance Fields (NeRF)~\cite{mildenhall2021nerf} achieve photorealistic rendering via continuous volumetric representations, their reliance on dense ray sampling and costly multi-layer perceptron (MLP) queries limits real-time performance. Recently, 3D Gaussian Splatting (3DGS)~\cite{kerbl20233d} has emerged as a prominent alternative by representing scenes with explicit 3D Gaussians and projecting them onto the image plane via tile-based rasterization. Despite its speed advantage on high-end workstations, representing complex scenes still requires millions of Gaussians. This large primitive count incurs substantial GPU memory consumption and heavy computational overhead during rasterization, making 3DGS difficult to deploy in resource-constrained scenarios such as autonomous driving and AR/VR.

\begin{table*}[tp]
    \centering
            
    \resizebox{1\linewidth}{!}{
    \addtolength{\tabcolsep}{-2pt}
    \begin{tabular}{lccccc}
        \Xhline{1.5px}
        \multicolumn{1}{c}{\textbf{Methods}} & \textbf{Sparsity} & \textbf{Sparse Level} & \textbf{Rendering Quality} & \textbf{Memory Usage} & \textbf{Pipeline Modification} \\
        \Xhline{1.5px}
        \textbf{Vanilla 3DGS} & \textbf{None} & \textbf{None} & \textcolor{MyNewLightGreen}{\textbf{High}} & \textcolor{MyRed}{\textbf{High}} & \textcolor{MyGreen}{\textbf{None}} \\
        \hline
        \textbf{Structuring \& Dimensionality Reduction} & \textbf{Static} & \textbf{Attribute} & \textcolor{MyNewLightGreen}{\textbf{High}} & \textcolor{MyYellow}{\textbf{Medium}} & \textcolor{MyRed}{\textbf{Large}} \\
        \hline
        \textbf{One-shot Pruning with Retraining} & \textbf{Static} & \textbf{Gaussian} & \textcolor{MyRed}{\textbf{Low}} & \textcolor{MyYellow}{\textbf{Medium}} & \textcolor{MyGreen}{\textbf{None}} \\
        \hline
        \textbf{Mask-assisted Sparse Training} & \textbf{Static} & \textbf{Gaussian} & \textcolor{MyYellow}{\textbf{Medium}} & \textcolor{MyYellow}{\textbf{Medium}} & \textcolor{MyNewLightGreen}{\textbf{Little}} \\
        \hline
        \textbf{MoG (This paper)} & \textbf{Dynamic} & \textbf{Gaussian} & \textcolor{MyGreen}{\textbf{Higher}} & \textcolor{MyGreen}{\textbf{Low}} & \textcolor{MyNewLightGreen}{\textbf{Little}} \\
        \Xhline{1.5px}
    \end{tabular}
    }
    \caption{Comparison between different methods.}
    \label{tab: method comparsion}
    \end{table*}

This deployment gap is particularly acute on mobile and embedded platforms due to stringent hardware constraints. For instance, the NVIDIA AGX Orin~\cite{karumbunathan2022orin}, a popular compute module for autonomous vehicles, provides only $3.4\%$ of the compute throughput of an NVIDIA A100 GPU. Similarly, the Snapdragon XR2 chip~\cite{qualcomm2019xr2}, widely used in AR/VR headsets, delivers just $4.2\%$ of the compute power of an NVIDIA RTX 4090. On AGX Orin, vanilla 3DGS achieves only 20 FPS on real-world scenes, falling far short of the 90 FPS target required for smooth VR and interactive applications. Achieving high-fidelity rendering under such tight compute and memory budgets remains a major system challenge.

To reduce memory footprint and accelerate rendering, recent works~\cite{bagdasarian20253dgszipsurvey3dgaussian, lee2025compression3dgaussiansplatting, orange, react, gemmgs} explore model compression and primitive reduction through \textbf{vector quantization}~\cite{liu2024compgs, nie2024c3d}, \textbf{structured representations}~\cite{lu2024scaffoldgs, wang2024contextgs}, and \textbf{Gaussian pruning}~\cite{fan2024lightgaussian, liu2025maskgaussian, lee2024compact, papantonakisReduced3DGS}. Among pruning approaches, MaskGaussian~\cite{liu2025maskgaussian} predicts an existence probability for each Gaussian and employs masked rasterization so that probabilistically suppressed Gaussians still receive gradients during training. While this allows iterative reassessment of Gaussian importance during optimization, the mask becomes fixed once training finishes, permanently removing pruned Gaussians. Consequently, existing pruning methods still produce a static set of Gaussians at inference time. Such static sparsity overlooks the fact that a Gaussian's contribution varies significantly across viewpoints, often leading to noticeable quality degradation in novel views.

In this paper, we introduce MoG, a view-adaptive routing framework that dynamically selects Gaussians during rendering while preserving the visual fidelity of dense models. Inspired by Mixture-of-Experts (MoE) architectures, MoG avoids the prohibitive runtime overhead of MLP-based gating and instead employs a lightweight, view-aware routing mechanism tailored to 3DGS. Specifically, each Gaussian is augmented with a compact 16-byte routing attribute comprising a normalized view-direction vector and a learned activation threshold. At runtime, MoG computes a view-dependent routing score from the camera pose and each Gaussian's routing attribute, generating a binary mask to filter out inactive primitives prior to sorting and rasterization.

To maintain rendering quality under dynamic routing, MoG jointly optimizes Gaussian attributes and routing parameters during training. Unlike static pruning methods, MoG employs a straight-through estimator that propagates gradients to the routing parameters of suppressed Gaussians, allowing their selection to be revised throughout training and preventing premature pruning across views. Coupled with a memory-efficient runtime implementation, MoG translates dynamic view-level sparsity into practical memory and latency reductions. As shown in Figure~\ref{fig: profiling}, MoG achieves a superior trade-off between rendering quality and GPU memory consumption compared to existing 3DGS optimization methods.

Our main contributions are summarized as follows:
\begin{itemize}
\item We propose MoG, a view-adaptive routing framework for 3DGS that dynamically selects Gaussians based on camera pose using a lightweight 16-byte attribute per Gaussian, combined with a straight-through estimator for end-to-end training.
\item We design a memory-efficient runtime pipeline that leverages dynamic routing to reduce peak GPU memory usage by $60\%$ compared to vanilla 3DGS.
\item Experiments demonstrate that MoG reduces the average active Gaussians per view by $63\%$ while preserving rendering quality over dense 3DGS.
\end{itemize}

\section{Background}

\subsection{3D Gaussian Splatting}

\begin{figure*}[tp] 

    \centering
    \includegraphics[width=1\linewidth]{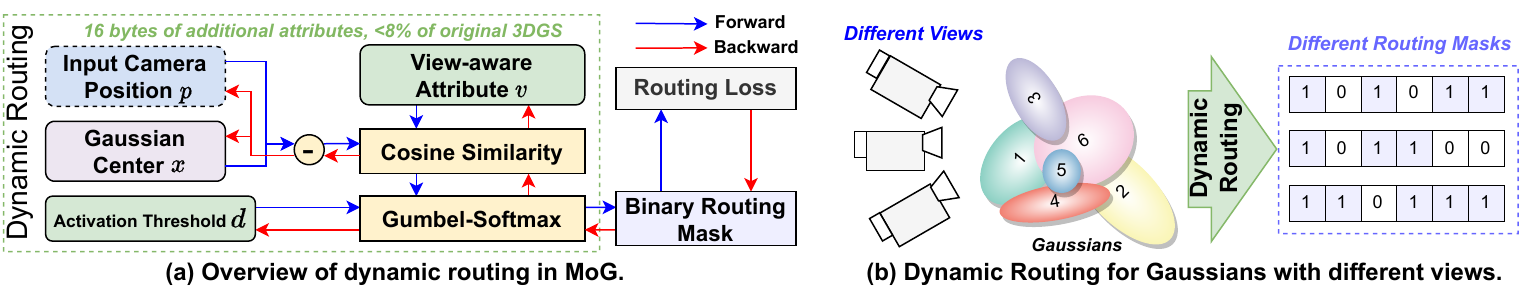}
    \caption{Proposed MoG Framework.
    (a) Overview of dynamic routing mechanism in MoG.
    We design view-aware attribute $\mathbf{v}$ and activation threshold $d$ (colored in \textcolor[RGB]{133, 184, 105}{green})
        to generate the routing mask.
    Our key dynamic routing contains two new computing modules, cosine similarity calculation and Gumbel-Softmax, to generate routing masks based on the dynamic input camera position $\mathbf{p}$ and added attributes.
    \textcolor[RGB]{0, 0, 255}{Blue}/\textcolor[RGB]{255, 0, 0}{Red} arrows indicate the forward/backward process dataflow.
    (b) An example of dynamic routing results when different camera views are input.
    Different camera positions lead to different masks via dynamic routing.
    }
    \label{fig: pipeline}
    \end{figure*}
3DGS~\cite{kerbl20233d} represents a scene as a set of anisotropic 3D Gaussian primitives rather than implicit neural fields. Real-world scenes are initialized from sparse SfM points and then densified during optimization. Each Gaussian $i$ stores a position $\mathbf{x}_i \in \mathbb{R}^3$, scale $\mathbf{s}_i \in \mathbb{R}^3$, rotation quaternion $\mathbf{q}_i \in \mathbb{R}^4$, opacity $o_i \in \mathbb{R}$, and view-dependent color encoded by spherical harmonics coefficients $\mathrm{SH}_i \in \mathbb{R}^{3(k+1)^2}$, where $k$ is the SH degree and equals 3 in the default setting, giving 48 color coefficients. In fp32 these attributes occupy 59 floats (236 bytes) per Gaussian, so the scene representation alone scales linearly with the number of Gaussians and quickly dominates memory for million-scale scenes.

Rendering is tile-based and runs on the GPU every frame. The renderer first culls Gaussians outside the camera frustum or with negligible opacity, projects the surviving 3D Gaussians into 2D ellipses, and assigns each ellipse to the $16 \times 16$ pixel tiles it overlaps. The resulting primitive-tile pairs are sorted by depth, and each tile performs front-to-back alpha blending over its sorted list. For a pixel $j$, if the contributing Gaussians are processed in depth order with per-pixel opacity $\alpha_i$ and color $\mathbf{c}_i$, the composited color is
\begin{equation}
    \mathbf{C}_j = \sum_i T_i\, \alpha_i\, \mathbf{c}_i,
    \qquad
    T_i = \prod_{l < i} (1 - \alpha_l),
\end{equation}
where $T_i$ is the transmittance reaching the $i$-th Gaussian in the sorted list. The per-frame cost of sorting, tile binning, and blending, as well as the working-set memory, grow with the number of visible Gaussians and their tile coverage. This is the workload that MoG reduces by selecting a smaller active set for each view.

\subsection{3DGS Compression}

\textbf{Structured and Low-Dimensional Representations.}
Scaffold-GS~\cite{lu2024scaffoldgs} organizes local Gaussians around learnable anchors, while HAC~\cite{chen2024hac} and HAC++~\cite{hac++2025} further organize Gaussian attributes in a hierarchical structure. These methods reduce redundant parameter storage by sharing information across primitives. Other approaches combine quantization with entropy coding or learned priors~\cite{liu2024compgs,nie2024c3d} to further improve compression.

\textbf{Pruning with Retraining.}
Pruning-based methods identify and remove less useful Gaussians, then fine-tune the remaining model to recover rendering quality. LightGaussian~\cite{fan2024lightgaussian} estimates the contribution of each Gaussian and samples redundant primitives according to an importance distribution, followed by retraining with a structure regularizer. Similar pipelines appear in PU3D~\cite{hanson2025pup}, Mini-Splatting~\cite{fang2024mini}, and other pruning and sparsification methods~\cite{lee2024safeguardgs,niemeyer2025radsplat}. Although effective, these methods ultimately define a fixed set of Gaussians shared by all viewpoints, overlooking the viewpoint-dependent dynamics of Gaussian routing.

\textbf{Mask-assisted Sparsification.}
Compact3DGS~\cite{lee2024compact} and LP-3DGS~\cite{zhang2024lp} learn masks during training to determine which Gaussians to retain. MaskGaussian~\cite{liu2025maskgaussian} learns an existence probability for each Gaussian and samples binary masks using Gumbel-Softmax~\cite{jang2017categoricalreparameterizationgumbelsoftmax}. Its masked rasterizer allows the existence probability to receive gradients even when the Gaussian is inactive. The resulting pruning decision is shared across views. MoG instead evaluates a learned routing rule for each Gaussian in the current view and filters inactive Gaussians before sorting.

\subsection{Analysis and Motivation}

Existing pruning methods, such as LightGaussian~\cite{fan2024lightgaussian}, Compact3DGS~\cite{lee2024compact}, and MaskGaussian~\cite{liu2025maskgaussian}, reduce memory and rendering cost by removing Gaussians with low estimated importance. Their pruning decisions are \emph{fixed once optimization ends}, so all views are rendered with the same set of Gaussians. However, the contribution of a Gaussian depends on the viewpoint through view-dependent appearance, visibility and occlusion. A Gaussian negligible from one viewpoint may be important from another, yet a fixed set must keep it for all views or discard it for all views. Table~\ref{tab: method comparsion} compares MoG with these methods. MoG selects Gaussians per view, reduces memory usage, and requires only a mask computed before sorting, leaving the downstream pipeline unchanged.

Mixture-of-Experts (MoE) models route each token to a subset of experts, which suggests routing Gaussians by viewpoint. Two properties of 3DGS make a direct transfer difficult. First, MoE gating is typically an MLP, and evaluating it for millions of Gaussians per frame adds overhead comparable to the saving it is meant to provide. Second, MoE saves dense matrix multiplications, while the cost of 3DGS~\cite{kerbl20233d} is dominated by sorting and rasterizing projected primitives. Routing must therefore be cheap and take effect before sorting.

We augment each Gaussian with a view-aware attribute $\mathbf{v} \in \mathbb{R}^3$ and a learned threshold $d \in \mathbb{R}$. Given camera pose $\mathbf{p}$, MoG computes a routing score together with $\mathbf{v}$, $d$ and binarizes it into a mask that decides which Gaussians enter rasterization. The active set can thus vary with the viewpoint at a cost of a few arithmetic operations per Gaussian.

Inactive Gaussians do not need full attributes on the GPU. The mask depends only on $\mathbf{v}$, $d$ and position $\mathbf{x}$, which together occupy 28 bytes per Gaussian compared with 236 bytes for the full attributes. We keep only $\mathbf{x}$, $\mathbf{v}$ and $d$ resident and fetch remaining attributes of active Gaussians on demand. Overlapping this transfer with computation hides most latency and lowers peak memory. Section~\ref{sec: MoG} details the full design.

\section{Proposed MoG}
\label{sec: MoG}

\subsection{Overview}

Figure~\ref{fig: pipeline} illustrates the MoG pipeline. The key observation is that the contribution of a Gaussian is view-dependent: its appearance changes with the viewing direction, and its visibility is affected by occlusion and opacity. MoG exploits this view-dependent redundancy by selecting, for each input view, an active subset of Gaussians to participate in rendering.
Each Gaussian has two learned routing parameters: a view-aware vector $\mathbf{v} \in \mathbb{R}^3$ and an activation threshold $d \in \mathbb{R}$. MoG uses these parameters, the camera position $\mathbf{p}$, and the Gaussian center $\mathbf{x}$ to compute a routing score and convert it into a binary mask. At inference, the mask excludes inactive Gaussians before sorting, so they are neither sorted nor rasterized.

During training, MoG adapts the masked rasterization of MaskGaussian~\cite{liu2025maskgaussian} to use a view-dependent mask. The mask gates contributions that pass the standard per-pixel $\alpha$ test of 3DGS~\cite{kerbl20233d}. Inactive Gaussians contribute neither color nor opacity and receive no direct compositing gradients for their geometry or appearance. A straight-through estimator allows their routing parameters to receive gradients, so a Gaussian that is inactive for a view can become active for that same view later in training.

\subsection{Dynamic Routing}
\label{sec: dynamic-routing}
The key to MoG is the use of view-aware attributes for each Gaussian, denoted as $\mathbf{v} \in \mathbb{R}^3$ and $d \in \mathbb{R}$. The attribute $\mathbf{v}$ encodes the Gaussian's positional relationship with the camera and has the same dimensionality as the camera position. We define the view similarity $f(G)$ between a Gaussian $G$ and the camera as the cosine similarity between $\mathbf{v}$ and the viewing vector $\mathbf{p}-\mathbf{x}$, where $\mathbf{p}$ is the camera position and $\mathbf{x}$ is the Gaussian center:
\begin{equation}
f(G) = \dfrac{\mathbf{v}}{||\mathbf{v}||} \cdot \dfrac{\mathbf{p} - \mathbf{x}}{||\mathbf{p} - \mathbf{x}||}
\label{eq: cos}
\end{equation}

\begin{algorithm}[tp]
    \caption{Memory-Efficient Data Loading.}
        \label{alg: implementation}
    
    \let\oldnl\nl    \newcommand{\nonl}{\renewcommand{\nl}{\let\nl\oldnl}}    
    \KwData{
    Input Camera Position $\mathbf{p}$ and Attributes of $N$ Gaussians $\mathcal{G}$
    }
    
    \textcolor[RGB]{113, 152, 107}{/************ \textbf{\texttt{Compute Mask}} *************/}
    
    \For{\textnormal{each Gaussian} $\mathcal{G}_i$  $\subset \mathcal{G}$ \textnormal{\textbf{parallel}}}
    {
        Load $\mathbf{x}_i$, $\mathbf{v}_i$, and $d_i$

        $\mathcal{M}(i) \leftarrow \mathbb{I}\left[\dfrac{\mathbf{v}_i}{\|\mathbf{v}_i\|}\cdot \dfrac{\mathbf{p} - \mathbf{x}_i}{\|\mathbf{p} - \mathbf{x}_i\|} > d_i\right]$
    }

    \textcolor[RGB]{113, 152, 107}{/********** \textbf{\texttt{Selective Load}} ***********/}

    \For{\textnormal{each Gaussian} $\mathcal{G}_i$  $\subset \mathcal{G}$ \textnormal{\textbf{parallel}}}
    {
        \If{$\mathcal{M}(i) = 1$}
        {
            Load $\mathbf{s}_i$, $\mathbf{q}_i$, $o_i$, and $\mathbf{SH}_i$
        }
    }

    \textbf{SubsequentKernels}( $\mathbf{x}_i$s, $\mathbf{s}_i$s, $\mathbf{q}_i$s, $o_i$s, and $\mathbf{SH}_i$s )

\end{algorithm}

The attribute $d$ represents a learned activation threshold for each Gaussian. Together with $f(G)$, it is used to compute a dynamic routing mask $\mathcal{M}(G) \in \{0,1\}$ that determines which Gaussians participate in rendering. This mask is recomputed for each frame based on the current camera position, enabling true view-adaptive sparsity. During training, the router constructs two-class logits $[f(G_i), d_i]$, with the first class corresponding to activation, and applies hard Gumbel-Softmax with a fixed temperature $\tau=1$. The forward pass produces a binary mask, while the backward pass uses a straight-through estimator to propagate gradients through the soft relaxation. Pixel color and transmittance are given by:
\begin{equation}
\mathbf{c}(\mathbf{x}) = \sum^N_{i=1} \mathcal{M}(i) \cdot \mathbf{c}_i \cdot \alpha_i \cdot T_i
\label{eq: render3}
\end{equation}
\begin{equation}
T_{i+1} = \mathcal{M}(i) \cdot (1 - \alpha_i) \cdot T_i + (1 - \mathcal{M}(i)) \cdot T_i
\label{eq: render4}
\end{equation}

During training, $\mathbf{v}$ and $d$ are updated alongside the original Gaussian attributes, allowing the model to learn both positional relevance and activation thresholds. After training, these attributes are stored with the Gaussians and used for \textit{dynamic routing at inference}. Importantly, no Gaussians are permanently pruned; each one can still contribute depending on the camera pose. This ensures that the sorting and rasterization stages are fully dynamic, adapting to the current view while maintaining rendering quality.

In summary, $\mathbf{v}$ encodes the global positional context of a Gaussian, while $d$ specifies its activation threshold. By combining these with the camera-dependent local information, MoG dynamically selects Gaussians per frame, compensating for any quality loss that could arise from sparsity. This mechanism makes our method truly dynamic, in contrast to static pruning approaches.

\begin{figure}

    \centering
    \includegraphics[width=1\linewidth]{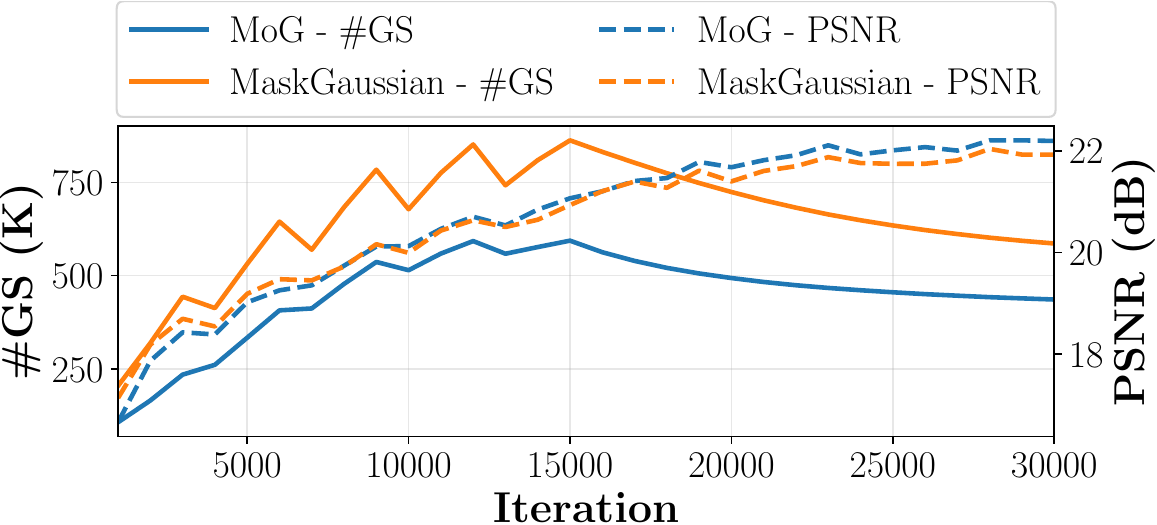}
    \caption{Evolution of the number of rendered Gaussians and PSNR during training for MoG and MaskGaussian.}
    \label{fig: train_plot}
\end{figure}

\begin{table*}[tp]
\centering

\resizebox{1\linewidth}{!}{
\begin{tabular}{lccccccccccccccc}
\Xhline{1.5px}
\multicolumn{1}{c}{\textbf{Dataset}} &
\multicolumn{5}{c}{Tanks\&Temples~\cite{knapitsch2017tanks}} &
\multicolumn{5}{c}{Deep Blending~\cite{hedman2018deep}} &
\multicolumn{5}{c}{Mip-NeRF360~\cite{barron2022mip}} \\

\multicolumn{1}{c}{\textbf{Metrics}} &
{PSNR$\uparrow$} & {SSIM$\uparrow$} & {LPIPS$\downarrow$} & {\#GS$\downarrow$} & {Memory$\downarrow$} &
{PSNR$\uparrow$} & {SSIM$\uparrow$} & {LPIPS$\downarrow$} & {\#GS$\downarrow$} & {Memory$\downarrow$} &
{PSNR$\uparrow$} & {SSIM$\uparrow$} & {LPIPS$\downarrow$} & {\#GS$\downarrow$} & {Memory$\downarrow$} \\
\Xhline{1.5px}

3DGS~\cite{kerbl20233d} &
\cellcolor{MyGreen!10}23.75 &
\cellcolor{MyGreen!35}0.848 &
\cellcolor{MyGreen!35}0.178 &
1.572 & 833 &
\cellcolor{MyGreen!10}29.82 &
\cellcolor{MyGreen!10}0.910 &
\cellcolor{MyGreen!10}0.245 &
2.464 & 1093 &
\cellcolor{MyGreen!35}27.57 &
\cellcolor{MyGreen!35}0.817 &
\cellcolor{MyGreen!35}0.215 &
2.642 & 1254 \\
\hline

Compact3DGS~\cite{lee2024compact} &
23.34 & 0.842 & 0.182 & 1.198 & 447 &
29.64 & 0.906 & 0.246 & 1.679 &
\cellcolor{MyGreen!10}511 &
27.04 & 0.797 & 0.247 & 1.825 & 767 \\
\hline

LightGaussian~\cite{fan2024lightgaussian} &
23.59 & 0.846 &
\cellcolor{MyGreen!10}0.179 &
\cellcolor{MyGreen!10}0.726 &
\cellcolor{MyGreen!10}419 &
29.60 & 0.904 & 0.249 & 1.123 & 550 &
27.42 & 0.810 & 0.226 &
\cellcolor{MyGreen!10}1.270 &
\cellcolor{MyGreen!10}754 \\
\hline

MaskGaussian~\cite{liu2025maskgaussian} &
23.71 &
\cellcolor{MyGreen!10}0.847 &
\cellcolor{MyGreen!35}0.178 &
0.742 & 471 &
29.69 & 0.907 & 0.247 &
\cellcolor{MyGreen!10}0.913 & 549 &
27.44 & 0.811 & 0.224 & 1.510 & 844 \\
\hline

RDO-Gaussian~\cite{wang2024end} &
23.36 & 0.844 & 0.181 & 0.908 & 595 &
29.63 & 0.905 & 0.246 & 1.475 & 670 &
27.09 & 0.794 & 0.250 & 1.860 & 992 \\
\Xhline{1.5px}

\textbf{MoG (ours)} &
\cellcolor{MyGreen!35}23.78 &
\cellcolor{MyGreen!35}0.848 &
\cellcolor{MyGreen!35}0.178 &
\cellcolor{MyGreen!35}0.650 &
\cellcolor{MyGreen!35}329 &
\cellcolor{MyGreen!35}30.12 &
\cellcolor{MyGreen!35}0.916 &
\cellcolor{MyGreen!35}0.241 &
\cellcolor{MyGreen!35}0.703 &
\cellcolor{MyGreen!35}405 &
\cellcolor{MyGreen!10}27.52 &
\cellcolor{MyGreen!10}0.813 &
\cellcolor{MyGreen!10}0.221 &
\cellcolor{MyGreen!35}1.085 &
\cellcolor{MyGreen!35}579 \\
\Xhline{1.5px}
\end{tabular}
}
\caption{
    Overall quantitative comparison between proposed MoG and previous works across three datasets.
    \# GS (Millions) represents the number of Gaussians used during inference.
    Memory represents the memory usage in megabytes (MB).
    The \colorbox{MyGreen!35}{best} and \colorbox{MyGreen!10}{second-best} results are highlighted.
    Results are averaged over test views only.
}
\label{table: main_results}
\end{table*}

\begin{figure*}[t] 

    \centering
    \includegraphics[width=1\linewidth]{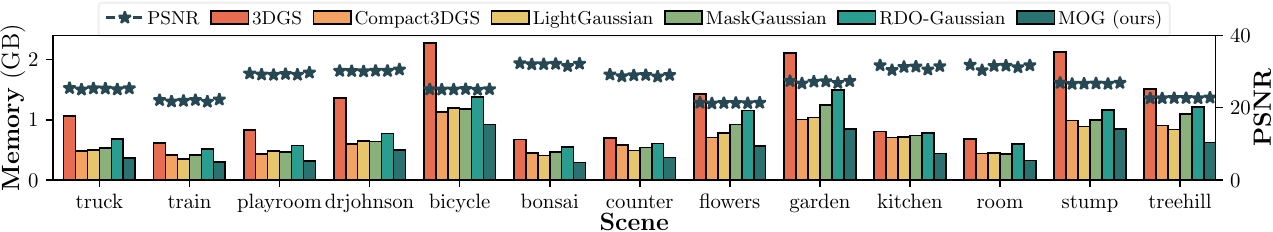}
    \caption{Comparison of memory usage (GB) and rendering quality (PSNR) between the proposed MoG and baselines on various scenes. Our MoG achieves the lowest memory usage on all 13 scenes.}
    \label{fig: memory}
    \end{figure*}

\subsection{Dynamic Routing-Based Training}
\label{sec: training}

To support view-adaptive sparsity, MoG introduces a training strategy that jointly optimizes Gaussian attributes and dynamic routing masks. Unlike static pruning approaches~\cite{liu2025maskgaussian}, our straight-through routing mechanism allows the routing parameters of suppressed Gaussians to receive gradients, preventing irreversible pruning and stabilizing routing across views. While the gradient computation follows standard backpropagation (as described in Eq.~\ref{eq: define b} and Eq.~\ref{eq: gradient M}, total loss $\mathcal{L}$ defined in Eq.~\ref{eq: total loss}), the key mechanism lies in dynamically generating view-dependent masks for each Gaussian. This design allows iterative reassessment of Gaussian importance across viewpoints, enabling aggressive sparsity during inference without compromising visual quality.
\begin{equation}
\mathbf{b}_{i+1} = \dfrac{1}{T_{i+1}}\sum\limits_{j=i+1}^{N} \mathcal{M}(j) \cdot \mathbf{c}_j \cdot \alpha_j \cdot T_j
\label{eq: define b}
\end{equation}

Here, $\mathbf{b}_{i+1}$ denotes the accumulated color behind Gaussian $i$, normalized by the transmittance $T_{i+1}$.
\begin{equation}
\dfrac{\partial \mathcal{L}}{\partial \mathcal{M}(i)} = \alpha_i \cdot T_i \cdot \dfrac{\partial \mathcal{L}}{\partial \mathbf{c}(\mathbf{x})} \cdot (\mathbf{c}_i - \mathbf{b}_{i+1})
\label{eq: gradient M}
\end{equation}

To regulate the average number of active Gaussians while supporting dynamic, view-adaptive routing, we incorporate a squared routing loss $\mathcal{L}_{route}$ similar to MaskGaussian ($\mathcal{L}_m$) as a regularization term. Weighted by hyperparameter $\lambda_{route}$, this loss is combined with the rendering loss ($\mathcal{L} = \mathcal{L}_{\text{render}} + \lambda_{route} \cdot \mathcal{L}_{route}$) to encourage sparsity while allowing the routing parameters of suppressed Gaussians to receive gradients, ensuring that routing remains stable across views and visual fidelity is preserved.
\begin{equation}
\mathcal{L}_{route} = \Big( \frac{1}{N}\sum\limits_{i=1}^N \mathcal{M}(i)\Big )^2
\label{eq: total loss}
\end{equation}

Figure~\ref{fig: train_plot} illustrates the evolution of the number of Gaussians involved in rendering and PSNR during training for MoG, compared with MaskGaussian. It can be observed that our method consistently uses fewer Gaussians throughout training, achieving more efficient mask-based training. At the same time, it attains higher PSNR, demonstrating the superiority of dynamic routing over static mask sparsity.

\subsection{Dynamic Routing-Based Inference}
\label{sec: inference}
Unlike prior pruning-based methods such as MaskGaussian~\cite{liu2025maskgaussian}, MoG performs \emph{view-adaptive sparsity} at inference time. All Gaussians retain their learned view descriptor $\mathbf{v}$ and activation threshold $d$, and none are permanently removed during training. As a result, every Gaussian remains eligible for activation at runtime, preserving the representational capacity of the dense 3DGS model while eliminating the irreversibility inherent to static pruning.

\begin{figure*}[t] 

    \centering
    \includegraphics[width=1\linewidth]{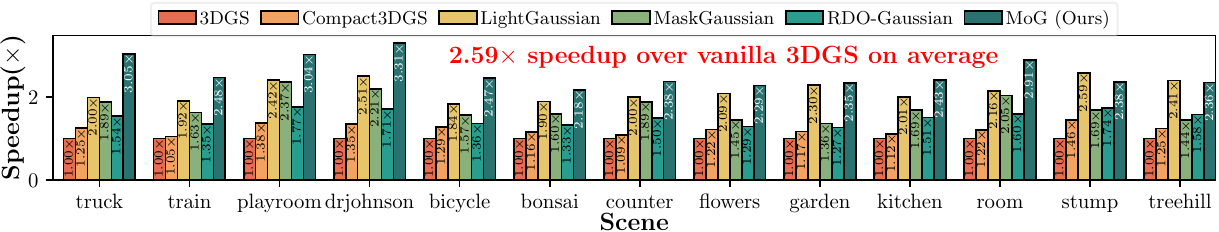}
    \caption{Speedup comparison between our MoG and baselines. MoG achieves $2.59\times$ speedup over vanilla 3DGS on average.}
    \label{fig: latency}
    \end{figure*}

\begin{figure*}[t] 

    \centering
    \includegraphics[width=1\linewidth]{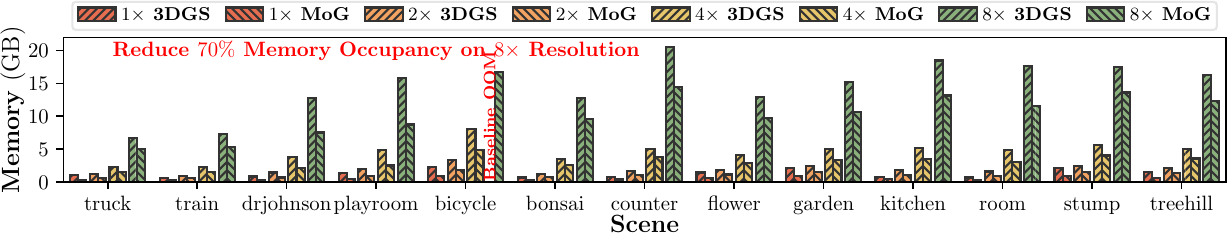}
    \caption{Memory usage (GB) comparison between the proposed MoG and vanilla 3DGS for rendering with various resolutions, including $1\times$, $2\times$, $4\times$, and $8\times$.
    Vanilla 3DGS is out of memory (OOM) on scene \textit{bicycle} of Mip-NeRF360 with $8\times$ resolution while MoG can still execute normally.}
    \label{fig: resolution}
    \end{figure*}

At inference, MoG executes the deterministic routing function described in Section~\ref{sec: dynamic-routing}, using the fixed attributes learned during training. Given the camera pose $\mathbf{p}$, the routing function deterministically produces the binary activation mask $\mathcal{M}(i)=\mathbb{I}[f(G_i)>d_i]$ for each Gaussian, without Gumbel noise. This lightweight evaluation dynamically reassesses Gaussian relevance for each viewpoint, allowing only Gaussians selected for the current viewpoint to participate in rasterization.

By decoupling training-time learning of routing behavior from inference-time activation, MoG enables aggressive, pose-dependent sparsity without discarding any Gaussians. This design yields substantially higher rendering fidelity than static pruning approaches, while significantly reducing the number of Gaussians processed per frame.

\subsection{Memory-Efficient Implementation}
\label{sec: implementation}
As shown in Eq.~\ref{eq: cos}, the similarity function $f(\cdot)$ depends only on the view-aware attribute $\mathbf{v}$, the Gaussian position $\mathbf{x}$, and the camera position $\mathbf{p}$. The mask is generated based on $f(\cdot)$ and the activation threshold $d$, and only the Gaussians that pass the mask require additional attributes---such as scale $\mathbf{s}$ and opacity $o$---for subsequent stages like rasterization.

To reduce memory consumption, as  illustrated in Algorithm~\ref{alg: implementation}, we keep only $\mathbf{x}$, $\mathbf{v}$ and $d$ in GPU memory for routing mask generation, and store all other attributes in CPU memory. During rendering, only the attributes of non-masked Gaussians are transferred to the GPU. This selective loading strategy substantially lowers peak memory usage. We further employ asynchronous data replication to overlap transfer latency with computation, improving the runtime efficiency and real-time performance of 3DGS.

\section{Evaluation}
\label{sec: evaluation}

\subsection{Methodology}

\begin{figure}[t] 

    \centering
    \includegraphics[width=1\linewidth]{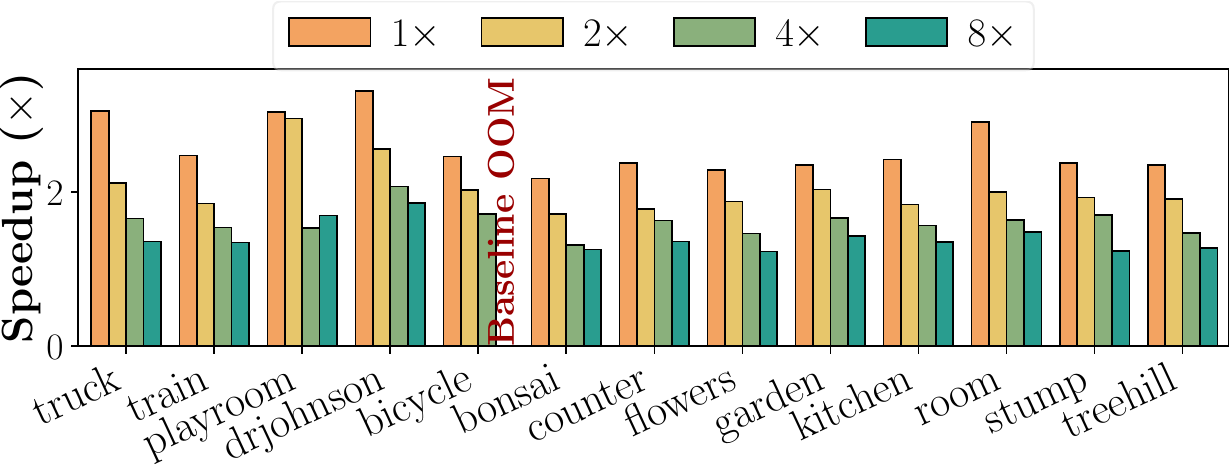}
    \caption{Speedup achieved by MoG over vanilla 3DGS for rendering with various resolutions.}
    \label{fig: resolution-speedup}
    \end{figure}

\begin{figure}[t] 

    \centering
    \includegraphics[width=1\linewidth]{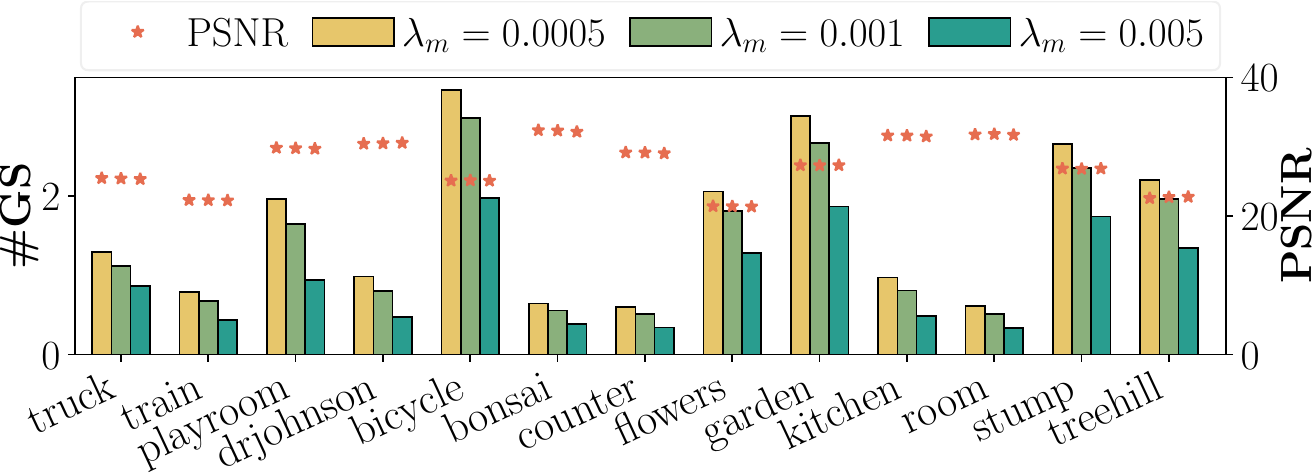}
    \caption{Sensitivity study of $\lambda_{route}$. 
    As $\lambda_{route}$ increases, the number of Gaussians decreases while rendering quality remains high and stable.}
    \label{fig: lambda}
    \end{figure}

\textbf{Datasets and Metrics.}
To evaluate the rendering quality and memory performance improvement, we conduct experiments using three representative real-world datasets: Tanks \& Temples~\cite{knapitsch2017tanks}, Deep Blending~\cite{hedman2018deep}, and Mip-NeRF 360~\cite{barron2022mip}. In total, we evaluate across 13 scenes.
We report metrics including the peak signal-to-noise ratio (PSNR), structural similarity (SSIM), perceptual similarity as
measured by LPIPS~\cite{zhang2018unreasonable}, the number of Gaussians used, peak memory usage, and rendering latency.
Higher PSNR/SSIM and lower LPIPS indicate better rendering quality.

\begin{figure*}[t]

    \centering
    \subfloat[\small Ground Truth]{\includegraphics[width=0.28\linewidth]{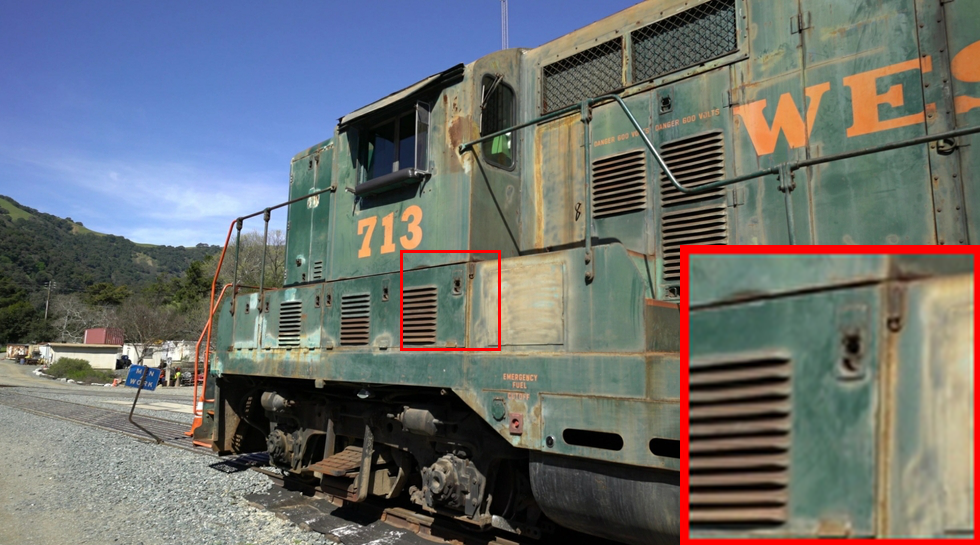}}
    \hfill
    \subfloat[\small Our MoG]{\includegraphics[width=0.28\linewidth]{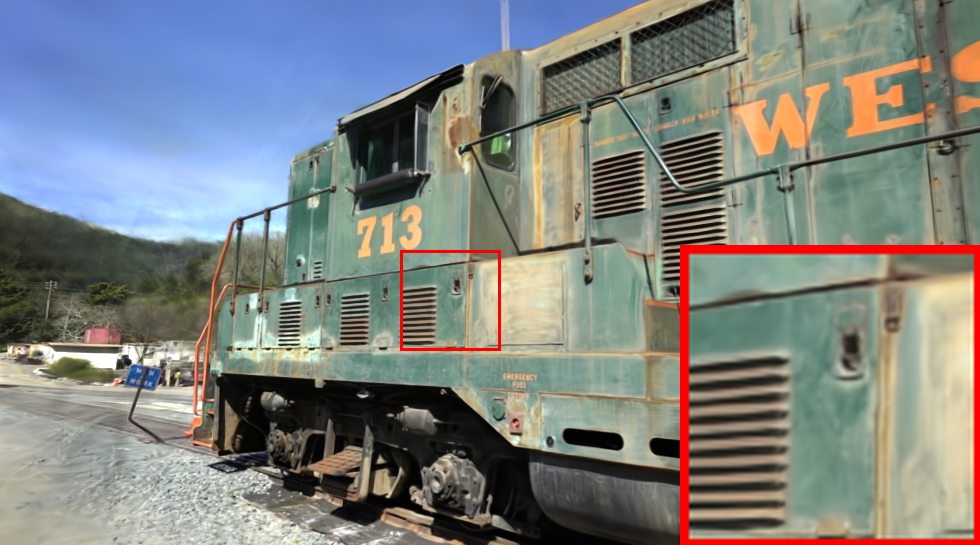}}
    \hfill
            \subfloat[\small MaskGaussian]{\includegraphics[width=0.28\linewidth]{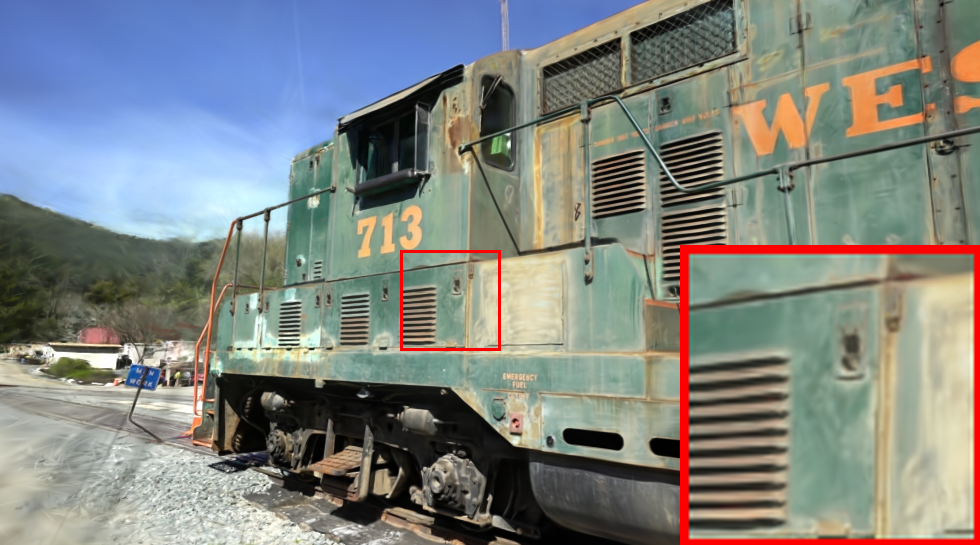}}
    \caption{Rendering details on the \textit{train} scene. MoG demonstrates superior performance over MaskGaussian in capturing details.}
    \label{fig: detail}
    \end{figure*}

\begin{table*}[t]
        \centering

    \addtolength{\tabcolsep}{-2pt}
\resizebox{1\linewidth}{!}{
\begin{tabular}{cccccccccccccc}
    \Xhline{1.5px}
    \textbf{Scenes} & \textbf{truck} & \textbf{train} & \textbf{drjohnson} & \textbf{playroom} & \textbf{bicycle} & \textbf{bonsai} & \textbf{counter} & \textbf{flower} & \textbf{garden} & \textbf{kitchen} & \textbf{room} & \textbf{stump} & \textbf{treehill}\\
    \Xhline{1.5px}
    \textbf{Average}  & 0.756M&0.439M&0.943M&0.466M&1.984M&0.385M&0.341M&1.264M&1.875M&0.493M&0.334M&1.658M&1.351M \\\hline
\textbf{Maximum} & 0.759M&0.446M&0.958M&0.469M&1.987M&0.386M&0.342M&1.266M&1.880M&0.494M&0.335M&1.659M&1.354M \\\hline
\textbf{Minimum} & 0.753M&0.433M&0.928M&0.465M&1.980M&0.385M&0.340M&1.262M&1.871M&0.493M&0.334M&1.656M&1.348M \\\hline
\textbf{Standard Deviation} & 0.001M&0.003M&0.009M&0.001M&0.002M&0.000M&0.001M&0.001M&0.002M&0.000M&0.000M&0.001M&0.001M \\
    \Xhline{1.5px}
\end{tabular}
}
\caption{Stability of the number of active Gaussians across views. We report the mean, maximum, and minimum number of Gaussians used across training and test views for each scene, along with their standard deviation.}
\label{tab: stable}

\end{table*}

\textbf{Implementation and Baselines.} We implement the proposed MoG based on vanilla 3DGS source code and conduct evaluation on an NVIDIA RTX 3090 GPU (24GB memory). 
Each scene is trained for 30K iterations.
Apart from vanilla 3DGS~\cite{kerbl20233d}, we take four representative approaches as baselines: Compact3DGS~\cite{lee2024compact}, LightGaussian~\cite{fan2024lightgaussian}, MaskGaussian~\cite{liu2025maskgaussian} and RDO-Gaussian~\cite{wang2024end}. 
For fairness, we reproduce all the baselines using the same settings. Per-frame latency measurements include CPU-side attribute gathering, host-to-device transfer, synchronization, and rasterization for all evaluated baselines and MoG. All latency measurements are performed under cold-start conditions.

\subsection{Overall Performance}

\textbf{Active Gaussians and Rendering Quality.}
Table~\ref{table: main_results} summarizes rendering quality measured by PSNR, SSIM and LPIPS, peak GPU memory usage and the average number of active Gaussians per view. Compared with vanilla 3DGS, MoG reduces the average active Gaussians per view by $58.9\%$ on Mip-NeRF360, $58.7\%$ on Tanks \& Temples and $71.5\%$ on Deep Blending. This corresponds to $1.17\times$, $1.30\times$ and $1.17\times$ higher sparsity than the best performing baseline on each dataset. Despite this sparsity, MoG preserves rendering quality and even surpasses vanilla 3DGS on Tanks \& Temples and Deep Blending. 

\textbf{GPU Memory Usage.}
Figure~\ref{fig: memory} compares GPU memory usage and rendering quality across scenes. MoG uses the least GPU memory among the evaluated methods and outperforms vanilla 3DGS in rendering quality on most scenes. On average, MoG uses $43\%$ as much GPU memory as vanilla 3DGS. Because inactive Gaussians contribute neither color nor opacity to the current view, slightly outperforming the dense model suggests that the suppressed primitives have little influence on that view's image. 

\textbf{Rendering Latency.}
MoG has the lowest latency on 11 of the 13 scenes and nearly matches the fastest baseline on the other two (Figure~\ref{fig: latency}). MoG achieves an average speedup of $2.59\times$ over vanilla 3DGS. On \textit{drjohnson}, it achieves a $3.31\times$ speedup, compared with $2.51\times$ for the fastest baseline. Lower rendering latency can support higher frame rates in interactive applications.

Figure~\ref{fig: detail} provides qualitative comparisons with enlarged local regions. MoG preserves finer details than MaskGaussian, which reflects the advantage of view adaptive selection.

\subsection{Scalability at Higher Resolution}

Training and rendering higher-resolution 3DGS models typically result in increased latency and higher peak GPU memory usage, imposing greater demands on model performance.
To assess the scalability of MoG, we evaluate the memory usage and latency of MoG and vanilla 3DGS on higher resolutions, including $2\times$, $4\times$, and $8\times$, as illustrated in Figure \ref{fig: resolution}.
The results show that MoG substantially reduces the memory usage on each scene. 
On average, MoG consumes only $42.90\%$, $58.59\%$, $66.51\%$, $70.31\%$ of the memory used by vanilla 3DGS under the four resolutions, respectively. It is worth noting that vanilla 3DGS is out of memory (OOM) on the \textit{bicycle} scene with $8\times$ resolution (i.e., memory usage exceeding 24 GB), while MoG can perform inference using less than 17GB of memory.

\subsection{Sensitivity Analysis}

$\lambda_{route}$ directly penalizes the number of unmasked Gaussians that participate in rendering; a larger $\lambda_{route}$ naturally imposes stronger suppression on the number of Gaussians.
We train our MoG with various hyperparameters $\lambda_{route}$ for a sensitivity study.
Figure \ref{fig: lambda} presents the number of used Gaussians during inference and PSNR of MoG trained with $\lambda_{route}=0.0005/0.001/0.005$.
As the value of $\lambda_{route}$ increases, the number of Gaussians decreases while maintaining a stable rendering quality.
These results demonstrate MoG's robustness to variations in $\lambda_{route}$.

While maintaining stable rendering quality, $\lambda_{route}$ provides flexibility in the number of Gaussians, allowing users to select an appropriate value based on the resource constraints of the deployment platform.

\subsection{Stability and Dynamism across Views}
MoG selects Gaussians based on the camera position, so both the number and identity of active Gaussians may vary across views. Table~\ref{tab: stable} shows that the active count remains stable across views in all scenes. Unlike Table~\ref{table: main_results}, which reports averages over test views, Table~\ref{tab: stable} includes both training and test views. This explains the differences in reported Gaussian counts.

Stable active counts do not imply a fixed active set. On representative scenes from all three datasets, the mean cross-view intersection-over-union (IoU) of active sets is approximately $65\%$, and the activation-frequency histograms exhibit multiple peaks. These results indicate that MoG selects different Gaussians across views while maintaining a relatively stable active count. To evaluate the benefit of view-adaptive selection, we construct a static mask by ranking Gaussians according to their learned activation thresholds $d_i$ and matching the active count to MoG's mean active count. MoG achieves more than $3\%$ higher relative PSNR than this static baseline across test views.

\section{Conclusion}

This paper presents MoG, a dynamic routing framework for efficient 3D Gaussian Splatting. 
MoG augments each Gaussian primitive with compact view-aware attributes that enable simple computation of view-dependent activation masks. 
It supports adaptive sparsity during inference without permanently pruning any Gaussians, preserving the representation capacity of the original 3DGS model. 
A memory-efficient kernel is implemented to fully utilize the dynamic sparsity.
Extensive experiments demonstrate that MoG can effectively reduce peak memory usage and latency, while maintaining and even improving rendering quality. 
MoG complements existing compression and acceleration techniques and can be combined with future 3DGS
optimizations for further gains.

\bibliography{aaai2027}

@article{kerbl20233d,
  title={3d gaussian splatting for real-time radiance field rendering.},
  author={Kerbl, Bernhard and Kopanas, Georgios and Leimk{\"u}hler, Thomas and Drettakis, George},
  journal={ACM Trans. Graph.},
  volume={42},
  number={4},
  pages={139--1},
  year={2023}
}

@article{knapitsch2017tanks,
  title={Tanks and temples: Benchmarking large-scale scene reconstruction},
  author={Knapitsch, Arno and Park, Jaesik and Zhou, Qian-Yi and Koltun, Vladlen},
  journal={ACM Transactions on Graphics (ToG)},
  volume={36},
  number={4},
  pages={1--13},
  year={2017},
  publisher={ACM New York, NY, USA}
}

@article{hedman2018deep,
  title={Deep blending for free-viewpoint image-based rendering},
  author={Hedman, Peter and Philip, Julien and Price, True and Frahm, Jan-Michael and Drettakis, George and Brostow, Gabriel},
  journal={ACM Transactions on Graphics (ToG)},
  volume={37},
  number={6},
  pages={1--15},
  year={2018},
  publisher={ACM New York, NY, USA}
}

@inproceedings{barron2022mip,
  title={Mip-nerf 360: Unbounded anti-aliased neural radiance fields},
  author={Barron, Jonathan T and Mildenhall, Ben and Verbin, Dor and Srinivasan, Pratul P and Hedman, Peter},
  booktitle={Proceedings of the IEEE/CVF conference on computer vision and pattern recognition},
  pages={5470--5479},
  year={2022}
}

@inproceedings{lee2024compact,
  title={Compact 3d gaussian representation for radiance field},
  author={Lee, Joo Chan and Rho, Daniel and Sun, Xiangyu and Ko, Jong Hwan and Park, Eunbyung},
  booktitle={Proceedings of the IEEE/CVF Conference on Computer Vision and Pattern Recognition},
  pages={21719--21728},
  year={2024}
}

@article{fan2024lightgaussian,
  title={Lightgaussian: Unbounded 3d gaussian compression with 15x reduction and 200+ fps},
  author={Fan, Zhiwen and Wang, Kevin and Wen, Kairun and Zhu, Zehao and Xu, Dejia and Wang, Zhangyang and others},
  journal={Advances in neural information processing systems},
  volume={37},
  pages={140138--140158},
  year={2024}
}

@inproceedings{liu2025maskgaussian,
  title={Maskgaussian: Adaptive 3d gaussian representation from probabilistic masks},
  author={Liu, Yifei and Zhong, Zhihang and Zhan, Yifan and Xu, Sheng and Sun, Xiao},
  booktitle={Proceedings of the Computer Vision and Pattern Recognition Conference},
  pages={681--690},
  year={2025}
}

@inproceedings{wang2024end,
  title={End-to-end rate-distortion optimized 3d gaussian representation},
  author={Wang, Henan and Zhu, Hanxin and He, Tianyu and Feng, Runsen and Deng, Jiajun and Bian, Jiang and Chen, Zhibo},
  booktitle={European Conference on Computer Vision},
  pages={76--92},
  year={2024},
  organization={Springer}
}

@inproceedings{chen2024hac,
  title={Hac: Hash-grid assisted context for 3d gaussian splatting compression},
  author={Chen, Yihang and Wu, Qianyi and Lin, Weiyao and Harandi, Mehrtash and Cai, Jianfei},
  booktitle={European Conference on Computer Vision},
  pages={422--438},
  year={2024},
  organization={Springer}
}

@inproceedings{zhang2018unreasonable,
  title={The unreasonable effectiveness of deep features as a perceptual metric},
  author={Zhang, Richard and Isola, Phillip and Efros, Alexei A and Shechtman, Eli and Wang, Oliver},
  booktitle={Proceedings of the IEEE conference on computer vision and pattern recognition},
  pages={586--595},
  year={2018}
}

@article{mildenhall2021nerf,
    author = {Mildenhall, Ben and Srinivasan, Pratul P. and Tancik, Matthew and Barron, Jonathan T. and Ramamoorthi, Ravi and Ng, Ren},
    title = {NeRF: representing scenes as neural radiance fields for view synthesis},
    year = {2021},
    issue_date = {January 2022},
    publisher = {Association for Computing Machinery},
    address = {New York, NY, USA},
    volume = {65},
    number = {1},
    issn = {0001-0782},
    url = {https://doi.org/10.1145/3503250},
    doi = {10.1145/3503250},
    journal = {Commun. ACM},
    month = dec,
    pages = {99–106},
    numpages = {8}
    }

@misc{bagdasarian20253dgszipsurvey3dgaussian,
      title={3DGS.zip: A survey on 3D Gaussian Splatting Compression Methods}, 
      author={Milena T. Bagdasarian and Paul Knoll and Yi-Hsin Li and Florian Barthel and Anna Hilsmann and Peter Eisert and Wieland Morgenstern},
      year={2025},
      eprint={2407.09510},
      archivePrefix={arXiv},
      primaryClass={cs.CV},
      url={https://arxiv.org/abs/2407.09510}, 
}

@misc{jang2017categoricalreparameterizationgumbelsoftmax,
      title={Categorical Reparameterization with Gumbel-Softmax}, 
      author={Eric Jang and Shixiang Gu and Ben Poole},
      year={2017},
      eprint={1611.01144},
      archivePrefix={arXiv},
      primaryClass={stat.ML},
      url={https://arxiv.org/abs/1611.01144}, 
}

@article{hac++2025,
  title={HAC++: Towards 100X Compression of 3D Gaussian Splatting},
  author={Chen, Yihang and Wu, Qianyi and Lin, Weiyao and Harandi, Mehrtash and Cai, Jianfei},
  journal={arXiv preprint arXiv:2501.12255},
  year={2025}
}

@inproceedings{lu2024scaffoldgs,
  title={Scaffold-gs: Structured 3d gaussians for view-adaptive rendering},
  author={Lu, Tao and Yu, Mulin and Xu, Linning and Xiangli, Yuanbo and Wang, Limin and Lin, Dahua and Dai, Bo},
  booktitle={Proceedings of the IEEE/CVF Conference on Computer Vision and Pattern Recognition},
  pages={20654--20664},
  year={2024}
}

@inproceedings{liu2024compgs,
  title={CompGS: Efficient 3D Scene Representation via Compressed Gaussian Splatting},
  author={Liu, Xiangrui and Wu, Xinju and Zhang, Pingping and Wang, Shiqi and Li, Zhu and Kwong, Sam},
  booktitle={Proceedings of the 32nd ACM International Conference on Multimedia},
  year={2024}
}

@INPROCEEDINGS{nie2024c3d,
  author={Niedermayr, Simon and Stumpfegger, Josef and Westermann, Rüdiger},
  booktitle={2024 IEEE/CVF Conference on Computer Vision and Pattern Recognition (CVPR)}, 
  title={Compressed 3D Gaussian Splatting for Accelerated Novel View Synthesis}, 
  year={2024},
  volume={},
  number={},
  pages={10349-10358},
  doi={10.1109/CVPR52733.2024.00985}
}

@inproceedings{hanson2025pup,
  title={Pup 3d-gs: Principled uncertainty pruning for 3d gaussian splatting},
  author={Hanson, Alex and Tu, Allen and Singla, Vasu and Jayawardhana, Mayuka and Zwicker, Matthias and Goldstein, Tom},
  booktitle={Proceedings of the Computer Vision and Pattern Recognition Conference},
  pages={5949--5958},
  year={2025}
}

@article{zhang2024lp,
  title={Lp-3dgs: Learning to prune 3d gaussian splatting},
  author={Zhang, Zhaoliang and Song, Tianchen and Lee, Yongjae and Yang, Li and Peng, Cheng and Chellappa, Rama and Fan, Deliang},
  journal={Advances in Neural Information Processing Systems},
  volume={37},
  pages={122434--122457},
  year={2024}
}

@article{lee2024safeguardgs,
  title={SafeguardGS: 3D Gaussian Primitive Pruning While Avoiding Catastrophic Scene Destruction},
  author={Lee, Yongjae and Zhang, Zhaoliang and Fan, Deliang},
  journal={arXiv preprint arXiv:2405.17793},
  year={2024}
}

@inproceedings{fang2024mini,
  title={Mini-splatting: Representing scenes with a constrained number of gaussians},
  author={Fang, Guangchi and Wang, Bing},
  booktitle={European Conference on Computer Vision},
  pages={165--181},
  year={2024},
  organization={Springer}
}

@inproceedings{niemeyer2025radsplat,
  title={Radsplat: Radiance field-informed gaussian splatting for robust real-time rendering with 900+ fps},
  author={Niemeyer, Michael and Manhardt, Fabian and Rakotosaona, Marie-Julie and Oechsle, Michael and Duckworth, Daniel and Gosula, Rama and Tateno, Keisuke and Bates, John and Kaeser, Dominik and Tombari, Federico},
  booktitle={2025 International Conference on 3D Vision (3DV)},
  pages={134--144},
  year={2025},
  organization={IEEE}
}

@inproceedings{
wang2024contextgs,
title={Context{GS} : Compact 3D Gaussian Splatting with Anchor Level Context Model},
author={Yufei Wang and Zhihao Li and Lanqing Guo and Wenhan Yang and Alex Kot and Bihan Wen},
booktitle={The Thirty-eighth Annual Conference on Neural Information Processing Systems},
year={2024},
url={https://openreview.net/forum?id=W2qGSMl2Uu}
}

@misc{lee2025compression3dgaussiansplatting,
      title={Compression of 3D Gaussian Splatting with Optimized Feature Planes and Standard Video Codecs}, 
      author={Soonbin Lee and Fangwen Shu and Yago Sanchez and Thomas Schierl and Cornelius Hellge},
      year={2025},
      eprint={2501.03399},
      archivePrefix={arXiv},
      primaryClass={cs.CV},
      url={https://arxiv.org/abs/2501.03399}, 
}

@Article{papantonakisReduced3DGS,
      author       = {Papantonakis, Panagiotis and Kopanas, Georgios and Kerbl, Bernhard and Lanvin, Alexandre and Drettakis, George},
      title        = {Reducing the Memory Footprint of 3D Gaussian Splatting},
      journal      = {Proceedings of the ACM on Computer Graphics and Interactive Techniques},
      number       = {1},
      volume       = {7},
      month        = {May},
      year         = {2024},
      url          = {https://repo-sam.inria.fr/fungraph/reduced_3dgs/}
}

@techreport{karumbunathan2022orin,
  author = {Karumbunathan, Leela S.},
  title = {{NVIDIA Jetson AGX Orin} Series: A Giant Leap Forward for Robotics and Edge AI Applications},
  institution = {NVIDIA},
  year = {2022},
  month = jul,
  type = {Technical Brief},
  number = {TB\_10749-001\_v1.2},
  url = {https://www.nvidia.com/content/dam/en-zz/Solutions/gtcf21/jetson-orin/nvidia-jetson-agx-orin-technical-brief.pdf}
}

@misc{qualcomm2019xr2,
  author = {{Qualcomm Technologies}},
  title = {{Qualcomm Technologies} Announces the World's First {5G XR} Platform},
  year = {2019},
  month = dec,
  howpublished = {Press release, December 4},
  url = {https://www.qualcomm.com/news/releases/2019/12/qualcomm-technologies-announces-worlds-first-5g-xr-platform},
  note = {Accessed: December 1, 2026}
}

@INPROCEEDINGS{orange,
  author={Li, Haomin and Liang, Yue and Liu, Fangxin and Zhu, Bowen and Wang, Zongwu and Feng, Yu and Lu, Liqiang and Jiang, Li and Guan, Haibing},
  booktitle={2026 IEEE International Symposium on High Performance Computer Architecture (HPCA)}, 
  title={ORANGE: Exploring Ockham's Razor for Neural Rendering by Accelerating 3DGS on NPUs with GEMM-Friendly Blending and Balanced Workloads}, 
  year={2026},
  volume={},
  number={},
  pages={1-15},
  doi={10.1109/HPCA68181.2026.11408575}}

@INPROCEEDINGS{react,
  author={Li, Haomin and Liu, Fangxin and Zhu, Bowen and Chen, Jingtao and Wang, Zongwu and Guan, Chenyang and Song, Zhuoran and Feng, Yu and Lu, Liqiang and Jiang, Li and Guan, Haibing},
  booktitle={2027 IEEE International Symposium on High Performance Computer Architecture (HPCA)}, 
  title={REACT: Exploring Ockham’s Razor for Efficient and Accurate 3DGS Compression with GPU-Native Video and Texture Components}, 
  year={2027}}

@article{gemmgs,
  title={GEMM-GS: Accelerating 3D Gaussian Splatting on Tensor Cores with GEMM-Compatible Blending},
  author={Li, Haomin and Zhu, Bowen and Liu, Fangxin and Wang, Zongwu and Liang, Xinran and Jiang, Li and Guan, Haibing},
  journal={arXiv preprint arXiv:2604.02120},
  year={2026}
}

\end{document}